\pdfoutput=1
\documentclass[letterpaper]{article}
\usepackage{aaai2027}
\usepackage[hyphens]{url}
\usepackage{graphicx}
\usepackage{natbib}
\usepackage{caption}
\usepackage{booktabs}
\usepackage{amsmath}
\usepackage{amssymb}
\newcommand{\eventbound}{\textsc{EventBound-Lit}}
\newcommand{\yes}{\textsc{Yes}}
\newcommand{\nno}{\textsc{No}}
\newcommand{\auprc}{AUPRC}
\newcommand{\nauprc}{nAUPRC}

\newcommand{\quotetag}[1]{{\unskip\nobreak\hfil\penalty50\hskip1em\hbox{}\nobreak\hfil\mbox{#1}\parfillskip=0pt\finalhyphendemerits=0\par}}

\title{\eventbound:\\ What Do Narrative Transition Scores Measure?}
\author{
    Yupeng Tang
}
\affiliations{
    Georgia Institute of Technology\\
    Atlanta, Georgia, USA\\
    yupengtang@gatech.edu
}

\begin{document}

\maketitle

\begin{abstract}
Prior work links language-model (LM) surprise signals to human event segmentation of narratives, often as evidence that LMs track narrative structure. We ask what such scores measure.
\eventbound{} derives typed labels for 1{,}301 sentence gaps in 60 public-domain literary passages from LitBank's expert event and entity spans: an event-onset proxy, character, location, and entity shifts, and their broad union.
In a blind audit, two independent readers marked boundaries at 21\% of onset gaps and at 2--3\% of gaps without an annotated event.
We score 33 open-weight LMs with surprisal, KL update, and hidden-state change, and prompt four instruction-tuned models for \yes/\nno{} judgments.
Signals are selected on development passages and compared on held-out ones with a classifier that sees only local surface form.
On the broad union, this classifier ranks transitions more than twice as well as the selected LM score, and regressing the score on surface features roughly halves it.
Event onset is hard for every scalar score, even with the whole event in view; a trained probe of hidden states ranks onsets above fixed KL but below surface form.
Typed targets with surface controls separate what a score detects from how transitions are worded.
\end{abstract}

\begin{links}
    \link{Code}{https://github.com/yupengtang/eventbound-lit}
\end{links}

\section{Introduction}

\begin{figure*}[t]
\centering
\includegraphics{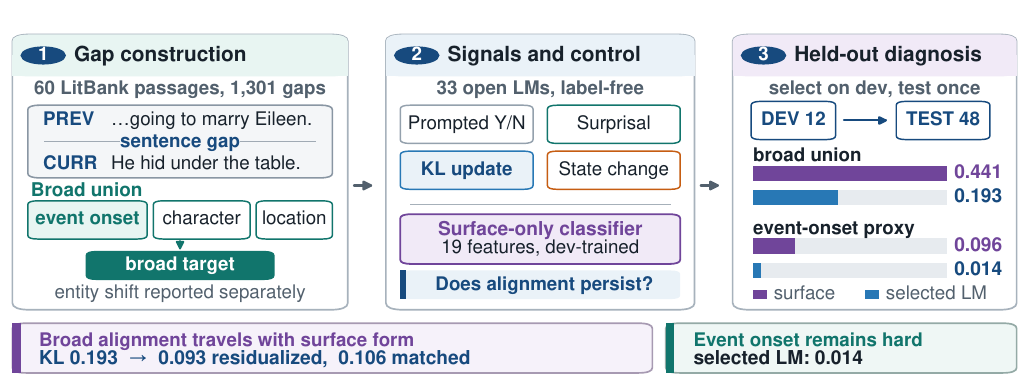}
\caption{Evaluation design and key diagnostics.
Expert event and entity spans define typed sentence-gap targets; the broad union combines event onset, character shift, and location shift, while entity shift is reported separately.
Label-free signals from 33 LMs are compared with a 19-feature surface classifier; model, signal, and layer are selected on 12 development passages and evaluated once on 48 test passages (\nauprc{}, test split).}
\label{fig:overview}
\end{figure*}

Consider two adjacent sentences from a LitBank excerpt of Joyce's \textit{A Portrait of the Artist as a Young Man}:
\begin{quote}
When they were grown up he was going to marry Eileen. $\mid$ He hid under the table.
\end{quote}
LitBank annotators \citep{sims-etal-2019-literary} mark ``hid'' as a realis event mention, while the preceding sentence describes only a planned future and contains none, so the gap is positive under our event-onset rule.
Yet the second sentence is five words long and built from common words, and the KL update signal selected on development onset labels places it among the lowest 2\% of all 1{,}047 test gaps.
The opposite holds for ``Some shady trees leaned over it, and rushes and water-lilies grew at the deep end.'', a descriptive sentence with no annotated event that receives one of the six highest scores.
We use this contrast to separate sensitivity to narrative transitions from sensitivity to how those transitions are worded.
Figure~\ref{fig:overview} summarizes the design.

The question matters because prior work has connected LM signals to human event segmentation.
Readers segment continuous experience into discrete events, and Event Segmentation Theory attributes the boundaries people report to moments of elevated prediction error \citep{zacks2007event,zacks2011prediction}.
\citet{michelmann2025llmsegment} found that boundaries derived from GPT-3 outputs align with human event annotations on narratives; \citet{kumar2023bayesian} found that GPT-2 Bayesian surprise, but not token surprisal, is associated with listeners' button-press boundaries in three stories.
These results are often summarized as LMs ``tracking'' narrative events.
Existing evaluations use few narratives, wide lag windows, and coarse alignment metrics, so narrative-state change and correlated surface variation remain entangled.

We measure alignment at individual sentence gaps with typed labels and explicit surface controls.
For each pair of adjacent sentences, we ask whether the second sentence begins a transition and whether a scalar signal ranks transition gaps above other gaps better than a classifier that sees only local text form.
Labels are derived deterministically from LitBank's expert event and entity annotations, which separates several changes that broad boundary scores ordinarily combine and makes their local surface correlates measurable.
A blind two-reader audit relates the event-onset proxy to boundaries that readers mark.

\eventbound{} contains 60 public-domain literary passages with five transition targets at each sentence gap. We evaluate 33 open LMs (124M--32B parameters) with label-free signals: surprisal, distributional update (a top-$k$ KL divergence between next-token distributions before and after the current sentence), and hidden-state change, and we prompt four instruction-tuned models for \yes/\nno{} judgments.
We compare these signals with a logistic classifier fit on development passages using only surface features such as sentence length, capitalization, punctuation, quotation, discourse cues, lexical overlap, and position.
The classifier estimates how much of each target is predictable from local form alone.

The results separate two regimes. On the broad union, the surface classifier exceeds the development-selected LM score by a wide margin under a paired passage bootstrap, and regressing the score on the 19 surface features removes about half of its alignment.
On the event-onset proxy every scalar score stays near the prevalence baseline. This holds when the scored window contains the whole event mention, for other vocabulary cutoffs, and for four prompted models.
Trained readouts of model states recover additional onset information, so the onset result describes the scalar scores rather than the models.
On later excerpts of the same works, the frozen surface classifier keeps its lead without refitting, and parameter count does not explain alignment within the evaluated range.
Organized around three estimands, target predictability from local form, score dependence on that form, and information recovered by trained readouts, these results turn aggregate boundary alignment into specific, testable claims about what a score detects.
The supplement follows the references.

\section{Related Work}

\paragraph{Event segmentation and LMs.}
Situation-model theories hold that readers track dimensions such as time, space, causality, and protagonists, updating when incoming text conflicts with the current model \citep{zwaan1998situation,kurby2008segmentation}.
Event Segmentation Theory ties reported boundaries to spikes in prediction error \citep{zacks2007event,zacks2011prediction}; event boundaries also align with transitions in cortical activity during narrative comprehension \citep{baldassano2017discovering}. Language models that better predict the next word also better predict neural and behavioral responses during language comprehension \citep{schrimpf2021neural}.
This account predicts that LM surprisal and distributional update should peak at boundaries if boundaries coincide with rapid model updating \citep{michelmann2025llmsegment,kumar2023bayesian}.
Computational work has also modeled expected and surprising event boundaries from commonsense and narrative-flow features \citep{wang-etal-2022-uncovering}.
Recent studies of LM-derived narrative measures show that topic selection and formulation choices change a likelihood-based narrative-flow result \citep{sunny-etal-2025-stories} and that a multi-model replication of narrative sequentiality changes conclusions under alternative specifications \citep{piper-etal-2026-fiction}.
We add typed gap-level targets and learned local-form controls, which locate where such measures gain their alignment.

\paragraph{Narrative representations.}
Narrative understanding has been evaluated through event chains, event-centered commonsense inference, story completion, and character representations \citep{chambers-jurafsky-2008-unsupervised,rashkin-etal-2018-event2mind,mostafazadeh-etal-2016-corpus,bamman-etal-2013-learning}.
Recent work probes finer discourse structure: coherence dependencies between narrative passages \citep{xu-etal-2024-fine}, discourse phenomena such as coreference and discourse relations \citep{zhu-etal-2024-large}, narrative arcs and turning points \citep{tian-etal-2024-large-language}, and temporal aspect in narrative inference \citep{de-langis-etal-2025-llms}.
These studies motivate our focus on local transitions while showing that no single operationalization exhausts narrative understanding.

\paragraph{LitBank.}
LitBank is an expert-annotated corpus covering roughly the first 2{,}000 words of 100 English literary works.
Its event layer marks asserted realis event mentions, which are words denoting actions or states that occur in the story world, with reported inter-annotator agreement of 82.1 F1 ($\kappa=0.813$) \citep{sims-etal-2019-literary}.
Its ACE-style entity layer covers person, location, GPE, facility, organization, and vehicle mentions, with 86.0 F1 agreement \citep{bamman-etal-2019-annotated}.
We build on these two layers because they provide documented, high-agreement supervision.

\paragraph{Prompting versus probabilities.}
Prompted \yes/\nno{} answers are an indirect readout. They describe what a model says about the text rather than its predictive distribution over the text, and they do not reliably reflect underlying probabilities \citep{hu-levy-2023-prompting}.
Prompt-based performance can survive semantically deficient prompts \citep{webson-pavlick-2022-prompt}, depend on the label space, input distribution, and format even when demonstration labels are randomized \citep{min-etal-2022-rethinking}, and show majority, recency, and common-token biases \citep{zhao2021calibrate}.
Prompting and instruction tuning made this interface widely used \citep{brown2020language,ouyang2022training}. We therefore treat prompted judgments as one candidate signal family and test it on four instruction-tuned models.

\paragraph{Text segmentation.}
Automatic segmentation research, including lexical cohesion \citep{hearst1997texttiling}, Bayesian methods \citep{eisenstein-barzilay-2008-bayesian}, and supervised neural models \citep{koshorek-etal-2018-text}, targets topical shifts and trains on boundary-annotated corpora.
\eventbound{} differs on both axes: its targets are typed narrative-state transitions inside topically continuous fiction, and its primary signals use no boundary supervision.

\section{Task and Benchmark}

\paragraph{Task.}
A passage is segmented into sentences $u_1,\ldots,u_n$.
Every non-initial sentence defines a candidate gap $g_j = u_{j-1}\mid u_j$.
A scoring method reads the passage incrementally and emits a scalar $s_j$ after reading $u_j$. A larger value indicates stronger evidence that $u_j$ begins something new relative to the preceding context. The model has therefore observed $u_j$ when it scores $g_j$; the task is to detect whether an operationalized transition holds at the current gap, not to predict a future one.

\paragraph{Passages.}
\eventbound{} contains 60 passages of 500--607 words, each the opening section of a distinct LitBank work, which maximizes work-level independence across an evaluation that spans 33 models, multiple signals, context conditions, and layers ($\approx$150 GPU-hours).
Passages are split by work into 12 development passages (254 gaps) and 48 test passages (1{,}047 gaps); all results below are on the test split, and any learned component is trained only on the development split.
The source-inventory order, extraction rule, and split were fixed before model scoring; passages were not selected using transition labels or model results.
We retain source provenance for every passage, since public-domain fiction may appear in LM pretraining corpora.

\paragraph{Transition labels.}
Table~\ref{tab:benchmark} summarizes the label set.
LitBank annotations are mapped to sentences through the character offsets of the BRAT source files, and five binary targets are derived for each gap.
Event onset is an event proxy: it holds when $u_j$ contains at least one LitBank realis event mention and $u_{j-1}$ contains none, so it marks the return of an annotated event mention, which may denote an action or a state, after a sentence without one. Gaps between two sentences that both contain event mentions are outside the rule by construction.
Character shift holds when the Jaccard distance between the person-mention sets of $u_{j-1}$ and $u_j$ is $\geq 0.75$ and the set for $u_j$ is nonempty. A mention set holds the lowercased mention strings of the sentence, without alias resolution; the entity layer of the 60 source files contains a single pronoun among 8{,}199 mentions.
We apply the same criterion to location, facility, and GPE mentions for location shift, and to all entity mentions for entity shift. Broad union is positive for an event onset, character shift, or location shift. Because entity shift overlaps heavily with character shift, we report it separately.
Throughout the paper, event refers to LitBank event mentions, while transition is the umbrella term.
The released labels use the BRAT sentence offsets. An earlier build indexed spans with the offsets of a different sentence segmentation. Every number in this paper uses the corrected mapping (passage texts, split, and model scores are unchanged), and a second, independent implementation reproduces all 6{,}505 gap-by-target values (supplement).

\begin{table}[t]
\centering
{\small
\begin{tabular}{lrr}
\toprule
 & Dev & Test \\
\midrule
Passages & 12 & 48 \\
Words & 6{,}285 & 24{,}766 \\
Sentences & 266 & 1{,}095 \\
Candidate gaps & 254 & 1{,}047 \\
\midrule
Event onsets & 48 \hfill ($0.19$) & 166 \hfill ($0.16$) \\
Character shifts & 137 \hfill ($0.54$) & 551 \hfill ($0.53$) \\
Location shifts & 72 \hfill ($0.28$) & 371 \hfill ($0.35$) \\
Entity shifts & 170 \hfill ($0.67$) & 734 \hfill ($0.70$) \\
Broad union & 184 \hfill ($0.72$) & 776 \hfill ($0.74$) \\
\bottomrule
\end{tabular}}
\caption{\eventbound{} statistics. Splits are by passage; parentheses give label prevalence $\pi$.}
\label{tab:benchmark}
\end{table}

\paragraph{Reader audit.}
To relate the targets to boundaries that readers mark, two independent readers who are not authors of this paper judged 130 gaps from seven randomly drawn test passages. They saw the full preceding context and the current sentence, but no labels or model scores, and marked whether a new event begins, whether the participants or location change, and what the preceding sentence contains.
The readers agreed on 125 of 130 boundary judgments (Cohen's $\kappa=0.716$).
Their boundaries concentrate where the onset rule looks: 14 of their 19 boundary marks fall on gaps whose current sentence contains an annotated event, although such gaps make up 27\% of the sample. The boundary rate is 21\% at onset gaps for both readers, against 2\% and 3\% at gaps whose current sentence has no annotated event.
The readers described 83 and 78 of the 96 event-free preceding sentences as ongoing state, description, or general commentary, which matches the LitBank definition of realis events.
The audit supports reading event onset as a typed event proxy that is enriched for reader-marked boundaries. Table~\ref{tab:audit} gives the counts, and Table~S1 in the supplement adds the readers' descriptions of the preceding sentences.

\begin{table}[t]
\centering
{\small\setlength{\tabcolsep}{4pt}
\begin{tabular}{@{}lrr@{}}
\toprule
Boundaries marked, by gap type & Reader A & Reader B \\
\midrule
Current sentence has an event (35) & 8/35 & 6/35 \\
\quad of which onset gaps (14) & 3/14 & 3/14 \\
Current sentence has no event (95) & 2/95 & 3/95 \\
All gaps (130) & 10/130 & 9/130 \\
\midrule
Agreement on ``a new event begins'' & \multicolumn{2}{r}{125/130, $\kappa=0.716$} \\
\bottomrule
\end{tabular}}
\caption{Blind reader audit of 130 test gaps from seven randomly drawn passages. The readers saw the preceding context and the current sentence, with no labels or scores.}
\label{tab:audit}
\end{table}

\section{Signals and Baselines}

A signal is label-free if its scalar score is computed without fitting to \eventbound{} labels.
For selection-aware results, the model, signal, and representation layer are selected on development labels and then fixed for test evaluation; test maxima are reported only as descriptive diagnostics.
The model suite covers GPT-2 \citep{radford2019language}, Pythia \citep{biderman2023pythia}, Mistral \citep{jiang2023mistral}, Llama 3 \citep{grattafiori2024llama3,meta2024llama32}, OLMo 2 \citep{olmo2024olmo2}, Gemma 3 \citep{gemma2025gemma3}, and Qwen2.5 and Qwen3 \citep{qwen2024qwen25,qwen2025qwen3}.

\paragraph{Prompted judgment.}
We present the preceding context and the current sentence and ask whether the current sentence begins a new event, answering \yes{} or \nno; the score is $\log p(\yes)-\log p(\nno)$.
We use eight templates: three \yes/\nno{} phrasings (basic; with an event definition; asking whether a boundary occurred before the current sentence) and one A/B-label variant, each with both answer orders.
The models are Qwen2.5-0.5B-Instruct, the case-study model, and Llama-3.1-8B-, Mistral-7B-, and Qwen2.5-7B-Instruct.

\paragraph{Surprisal.}
Unit surprisal is the average negative log-probability of the tokens in $u_j$ given the preceding context, while prefix surprisal uses only the first 16 tokens so that the rest of the sentence does not dilute transition evidence.
This definition follows expectation-based accounts of processing difficulty and their reading-time evidence \citep{hale2001probabilistic,levy2008expectation,demberg2008data,smith2013effect}; narrative reading corpora provide a complementary empirical setting \citep{futrell-etal-2018-natural}.
We also evaluate context entropy, the entropy of the next-token distribution before reading $u_j$.

\paragraph{Distributional (KL) update.}
Following the Bayesian-surprise motivation \citep{kumar2023bayesian}, we compare the model's next-token distribution before and after reading the first 16 tokens of $u_j$, with the preceding 512 tokens as context. Sentences of at most 16 tokens are read in full:
\begin{equation}
s^{\mathrm{KL}}_j = D_{\mathrm{KL}}\!\left(P_{\mathrm{post}} \,\middle\|\, P_{\mathrm{pre}}\right),
\end{equation}
where both distributions are restricted to the union of their top-100 token sets and renormalized on that union.
Vocabularies in the suite range from 32k to 262k tokens, and a fixed cutoff applies one rule to all 33 models; the top-100 union keeps 87--97\% of next-token probability mass on average for the selected models and avoids support mismatch.
A large value means the sentence moved the model's expectations about what comes next.

\paragraph{Representation change.}
For each transformer layer $\ell$, the signal is the cosine distance between attention-masked mean-pooled hidden states before and after appending the 16-token prefix of $u_j$,
$s^{\mathrm{repr}}_{j,\ell} = 1-\cos\big(\mathbf{h}^{\ell}_{\mathrm{pre}},\mathbf{h}^{\ell}_{\mathrm{post}}\big)$.
The model and layer are chosen on the development split. Layerwise analysis is common for transformer representations \citep{tenney-etal-2019-bert}, and probe accuracy requires care when read as evidence about encoded information \citep{belinkov2022probing}.

\paragraph{Surface features and the surface classifier.}
The surface feature set contains only local text form: sentence length and capitalization counts, quotation and punctuation markers, discourse-cue indicators (``meanwhile'', ``suddenly'', \ldots), bag-of-words Jaccard overlap between the two sentences, and fixed-interval position flags.
Each individual cue is evaluated as a baseline, and a logistic regression over all 19 cues is trained on the 254 development gaps and applied to the test split.
LM signals measure label-free alignment, while the supervised surface classifier estimates the target predictability available from local form. When the classifier is stronger, a high LM score alone cannot distinguish sensitivity to narrative state from sensitivity to how transitions are written.

\paragraph{Supervised probes.}
To read model states directly, we train logistic probes on development passages: on the Mistral-7B-Instruct KL score alone; on 34 Mistral-7B-Instruct features (33 layerwise cosine deltas plus KL); on those plus the 19 surface features; and on raw layer-7 hidden states of Mistral-7B (base), using the 4{,}096-dimensional post-minus-pre difference vector or an 8{,}192-dimensional concatenation reduced to 128 PCA components. Hyperparameters are selected by passage-grouped cross-validation within the development split.

\begin{table*}[t]
\centering
{\small
\begin{tabular}{llrrlrr}
\toprule
& \multicolumn{3}{c}{Broad union ($\pi=0.74$)} & \multicolumn{3}{c}{Event onset ($\pi=0.16$)} \\
\cmidrule(lr){2-4}\cmidrule(lr){5-7}
Signal family & Dev-selected model & \nauprc & \auprc & Dev-selected model & \nauprc & \auprc \\
\midrule
Surface classifier (supervised) & 19-feature logit & 0.441 & 0.855 & 19-feature logit & 0.096 & 0.240 \\
\midrule
KL update & Qwen3-0.6B-Base & 0.193 & 0.791 & Mistral-7B & 0.009 & 0.166 \\
Context entropy & Llama-3.1-8B-Inst. & 0.114 & 0.771 & Llama-3.2-3B-Inst. & 0.031 & 0.184 \\
Representation change & Qwen3-1.7B-Inst. (L7) & 0.059 & 0.756 & Llama-3.1-8B-Inst. (L9) & 0.014 & 0.170 \\
Prefix surprisal & Mistral-7B-Inst. & 0.052 & 0.755 & Llama-3.1-8B & $-$0.003 & 0.156 \\
Prompted margin (pooled) & Qwen2.5-0.5B-Inst. & 0.013 & 0.745 & Qwen2.5-0.5B-Inst. & 0.006 & 0.164 \\
Unit surprisal & Mistral-7B-Inst. & $-$0.013 & 0.738 & Mistral-7B-Inst. & 0.008 & 0.165 \\
Best single surface cue & discourse cue & $-$0.006 & 0.740 & fixed interval & $-$0.005 & 0.155 \\
\bottomrule
\end{tabular}}
\caption{Selection-aware test results by signal family on the broad union and event-onset proxy. Models and representation layers are chosen separately for each family and target on development data, then fixed on test. The prompted row is the fixed Qwen2.5-0.5B-Instruct case study, with all eight templates pooled into one ranking of gap-template rows. \nauprc{} $=0$ denotes the prevalence baseline.}
\label{tab:families}
\end{table*}

\section{Evaluation Protocol}

\paragraph{Why \auprc.}
Positive rates vary sharply across targets (0.16 for event onset vs.\ 0.74 for broad union; Table~\ref{tab:benchmark}), and the practical question is precision among the gaps a signal ranks highest.
Precision--recall analysis is informative under class imbalance because it focuses on the positive class \citep{davis2006relationship}; we summarize it with the area under the precision--recall curve, computed as average precision with tied scores grouped.
Because a random ranking already achieves \auprc{} $\approx \pi$, we report normalized
\begin{equation}
\mathrm{\nauprc} = \frac{\mathrm{\auprc} - \pi}{1 - \pi},
\end{equation}
which maps the prevalence baseline to 0 and a perfect ranking to 1 on every target.

\paragraph{Localization.}
\locf@1 measures how well a signal places transitions rather than ranks them. We select the $k$ highest-scoring gaps, where $k$ is the number of true transition gaps, and match predictions one-to-one to true transitions in the same passage within a tolerance of one gap, so that no true transition is credited twice.
Exact-match \locf@0 uses zero tolerance; both are reported in the supplement.

\paragraph{Coverage filter and statistics.}
A model/signal/layer combination enters comparisons only if it scores every gap (Gemma-3 4B and 12B produce no valid logits for text-only input and are excluded from logit-based signals; see the supplement).
Uncertainty estimates use a passage-cluster bootstrap (1{,}000 resamples of the 48 test passages), which preserves within-passage correlation; primary comparisons use paired cluster bootstraps.
All metrics and label thresholds were fixed before test evaluation.
Selection-aware comparisons choose the model, signal, and layer by development-set \nauprc{} and evaluate that choice once on test.

\section{Results}

\paragraph{Signal families.}
Table~\ref{tab:families} compares development-selected results per signal family on the two headline targets; Table~S2 in the supplement gives test results for each KL checkpoint.
KL update is the strongest label-free family on the broad target, and the development rule selects it over all 836 complete model, signal, and layer configurations.
On the onset proxy, every family stays within 0.04 of the prevalence baseline.
The prompted margin, which most directly asks a model whether a boundary occurred, is close to random on both targets.
The supervised surface classifier exceeds the development-selected LM signal on the broad target, with 0.441 versus 0.193 \nauprc{}, a paired gap of 0.249 (95\% CI $[0.128, 0.372]$, $p<0.001$; Table~\ref{tab:bootstrap}).
The classifier also exceeds the selected label-free signal on each of the other four targets, with every paired interval above zero (Table~\ref{tab:types}).

\paragraph{Selection stability.}
Five development-only selection rules yield broad-union test \nauprc{} of 0.193--0.247 and onset \nauprc{} of 0.008--0.014, all below the surface classifier. When development and test passages are resampled jointly, refitting the classifier and reselecting the LM signal in every replicate, the broad gap keeps a positive interval ($[0.008, 0.395]$; supplement).

\begin{table}[t]
\centering
{\small\setlength{\tabcolsep}{4pt}
\begin{tabular}{@{}l@{\enspace}r@{\enspace}r@{\enspace}r@{}}
\toprule
Comparison & $\Delta$ & 95\% CI & $p$ \\
\midrule
Broad: surface--selected LM & 0.249 & [0.128, 0.372] & $<0.001$ \\
Broad: surface--best LM$^*$ & 0.165 & [0.058, 0.284] & $<0.001$ \\
Broad: best KL--single cue$^*$ & 0.229 & [0.132, 0.324] & $<0.001$ \\
Broad: Mistral base--instr. & 0.013 & [$-$0.011, 0.036] & 0.140 \\
Onset: surface--selected LM & 0.083 & [0.022, 0.150] & 0.004 \\
Onset: surface--selected KL & 0.087 & [0.018, 0.156] & 0.016 \\
Onset: surface--best KL$^*$ & 0.042 & [$-$0.036, 0.113] & 0.151 \\
\bottomrule
\end{tabular}}
\caption{Paired passage-cluster bootstrap tests (1{,}000 resamples; percentile CIs; one-sided tail fractions with a plus-one correction; $\Delta$ \nauprc{} positive when the first method is higher).
$^*$Conditional on descriptive test-set selection.}
\label{tab:bootstrap}
\end{table}

\begin{figure}[t]
\centering
\includegraphics{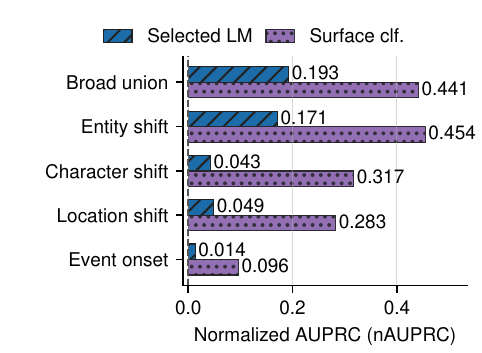}
\caption{Selection-aware \nauprc{} per transition type for the surface classifier and the development-selected label-free LM signal.}
\label{fig:types}
\end{figure}

\paragraph{The type asymmetry.}
Table~\ref{tab:types} and Figure~\ref{fig:types} break results down by transition type.
The broad union and entity shift are strongly predictable from local form: the target-specific surface classifiers reach 0.441 and 0.454 \nauprc{}, with 0.317 for character and 0.283 for location.
These types co-occur with local-form cues such as new names, capitalization, and sentence length, which a surface classifier can read.
The event-onset proxy behaves differently: the surface classifier reaches 0.096 and the development-selected LM signal 0.014, a paired difference of 0.083 ($p=0.004$).
Broad composite scores would hide this distinction.

\begin{table}[t]
\centering
{\small\setlength{\tabcolsep}{5pt}
\begin{tabular}{@{}llrr@{}}
\toprule
Target & Label-free LM signal & LM & Surf.\ clf. \\
\midrule
Broad union & Qwen3-0.6B-Base KL & 0.193 & 0.441 \\
Entity shift & Qwen3-0.6B-Base KL & 0.171 & 0.454 \\
Character shift & Llama-3.1-8B-Inst.\ entropy & 0.043 & 0.317 \\
Location shift & Qwen3-0.6B-Inst.\ entropy & 0.049 & 0.283 \\
Event onset & Llama-3.1-8B-Inst.\ repr.\ L9 & 0.014 & 0.096 \\
\bottomrule
\end{tabular}}
\caption{Selection-aware \nauprc{} by transition type. The label-free LM method is selected on development data for each target and then fixed on test; each surface classifier is trained for its target on development data. All five paired surface-minus-LM intervals exclude zero.}
\label{tab:types}
\end{table}

\paragraph{Trained readouts.}
The supervised probes (Table~\ref{tab:probes}) read model states with development labels.
On event onset, the 4{,}096-dimensional layer-7 state difference of Mistral-7B reaches 0.058 \nauprc{} (95\% CI $[0.028, 0.104]$), against 0.009 for fixed KL from the same model; the paired difference is 0.048 (95\% CI $[-0.005, 0.097]$).
On the broad union the same probe reaches 0.298 against 0.247 (difference 0.050, 95\% CI $[-0.074, 0.183]$).
The 34 scalar Mistral-7B-Instruct features show the same pattern on onset, 0.023 against 0.008 for their KL score, while the concatenated state reduced to 128 components stays near zero on both targets.
No readout of model states alone reaches the surface classifier on either target.

\begin{table}[t]
\centering
{\small\setlength{\tabcolsep}{4pt}
\begin{tabular}{@{}lrr@{}}
\toprule
Probe (trained on dev) & Broad & Onset \\
\midrule
Surface classifier & 0.441 & 0.096 \\
KL score only (Mistral-7B-Inst., 1 feat.) & 0.234 & 0.008 \\
Layerwise deltas $+$ KL (Mistral-7B-Inst., 34) & 0.255 & 0.023 \\
Surface $+$ LM (53 feat.) & 0.423 & 0.095 \\
Hidden-state diff (Mistral-7B, L7, 4096-dim) & 0.298 & 0.058 \\
Hidden-state concat (Mistral-7B, L7, PCA-128) & $-$0.016 & 0.007 \\
\midrule
Fixed KL, Mistral-7B-Inst. & 0.234 & 0.008 \\
Fixed KL, Mistral-7B & 0.247 & 0.009 \\
\bottomrule
\end{tabular}}
\caption{Passage-grouped supervised probes (\nauprc, test split). Scalar-feature probes use Mistral-7B-Instruct scores and full-state probes use Mistral-7B base states; the fixed KL rows give the label-free reference for each checkpoint.}
\label{tab:probes}
\end{table}

\paragraph{Surface controls.}
We next test how much of the LM score's alignment travels with measured surface form. Regressing the development-selected broad KL score on all 19 standardized surface features, without labels, lowers its \nauprc{} from 0.193 to 0.093 (drop CI $[0.057, 0.143]$ with the regression refit in every resample).
Minimum-cost one-to-one matching on the same features keeps all members of the smaller class and an equally sized subset of the larger class. Over the 542 matched gaps it reduces the mean absolute standardized imbalance from 0.161 to 0.043, and both the surface classifier (0.074) and the selected KL score (0.106) lose most of their broad-target alignment.
Rebuilding the shift labels at Jaccard thresholds 0.50 and 1.00 preserves the surface-over-KL ordering (0.489 vs.\ 0.211 and 0.328 vs.\ 0.161).
A probe that combines the 19 surface features with 34 LM features reaches 0.423 \nauprc{} against 0.441 for surface features alone.
We read residualization and matching as association diagnostics: they measure how much of a score's alignment moves together with measured local form.

\paragraph{Observation window and vocabulary.}
KL is scored after 16 tokens, while the onset label looks at the whole sentence. With the exact Mistral tokenizer, 128 of the 166 onset positives (77.1\%) have their event mention fully inside the first 16 tokens, and 151 (91.0\%) inside 32.
Keeping only the fully observed positives together with all 881 negatives, the development-selected Mistral KL reaches 0.006 onset \nauprc.
Scoring after 32 tokens or after the whole sentence gives $-0.005$ and $-0.016$, against 0.009 at 16 tokens, and full-vocabulary KL gives 0.010.
Top-50, top-500, and full-vocabulary KL give 0.009--0.010 on onset and 0.245--0.249 on broad.
Over three checkpoints (Mistral-7B, Llama-3.1-8B, Qwen3-0.6B-Base), three windows, and four cutoffs, the best of the 36 broad settings reaches 0.384, below the surface classifier's 0.441.
The low onset score holds once the model has read the event.

\paragraph{Entity identity, later excerpts, and prompted models.}
Rebuilding the mention sets from LitBank's gold coreference layer, including pronouns, and reselecting on development data gives broad \nauprc{} 0.369 for the surface classifier against 0.108 for the selected LM score.
On the next non-overlapping excerpt of all 60 works (1{,}242 test gaps), with the classifier and the LM score frozen from the opening passages, the surface classifier leads on onset, 0.213 against 0.044 (paired CI $[0.089, 0.238]$), and on broad union, 0.371 against 0.294.
With the same eight templates, Llama-3.1-8B-, Mistral-7B-, and Qwen2.5-7B-Instruct reach broad \nauprc{} between $-0.010$ and 0.109 and onset \nauprc{} between 0.012 and 0.065 (mean over templates), all below the surface classifier.
For Qwen2.5-0.5B-Instruct the template mean is 0.026 broad, and placing \nno{} first raises broad \auprc{} by 0.032 on average over the three \yes/\nno{} phrasings, consistent with \citet{hu-levy-2023-prompting}.

\paragraph{Scale and instruction tuning.}
We treat scale and instruction tuning as secondary analyses because apparent scale effects can depend strongly on the chosen metric and sampling density \citep{schaeffer2023emergent}.
Across all 28 checkpoints with complete KL scoring, the rank correlation between nominal parameter count and broad-target \nauprc{} is $\rho=0.09$ ($p=0.65$); the best broad KL score comes from Qwen2.5-0.5B (0.276), and GPT-2 at 124M (0.223) is above Qwen3-32B (0.204).
Within the Qwen3 base series, where architecture, tokenizer, and data are held constant, performance is non-monotonic from 0.6B to 14B (0.193, 0.197, 0.224, 0.194, 0.212).
Instruction tuning has no consistent direction: the instruct checkpoint is lower in 6 of 12 matched pairs, and the Mistral-7B pair differs by 0.013 ($p=0.140$).
Within the evaluated range, parameter count does not explain transition alignment (Figure~S1 and Table~S2 in the supplement).

\section{Error Analysis}
\begin{table}[t]
\centering
{\small
\begin{tabular}{@{}lrrrrr@{}}
\toprule
Cell & $n$ & Words & Events & Surprisal & KL \\
\midrule
True positive & 22 & 25.5 & 1.77 & 1.57 & 16.3 \\
False positive & 144 & 25 & 0.66 & 1.42 & 15.4 \\
Missed onset & 144 & 19 & 1.76 & 1.98 & 9.5 \\
True negative & 737 & 17 & 0.53 & 2.00 & 8.9 \\
\bottomrule
\end{tabular}}
\caption{Onset outcome cells for Mistral-7B KL at $k=166$: median words in the current sentence, mean annotated event mentions in it, mean token surprisal, and median KL.}
\label{tab:errors}
\end{table}

Which gaps does KL update rank high and low on the onset target?
We take the development-selected Mistral-7B KL score, mark as predicted the 166 highest-scoring test gaps, one per true onset, and compare the four outcome cells (Table~\ref{tab:errors}).
The 144 false positives are long, with a median of 25 words against 17 for true negatives, and contain few event mentions (0.66 on average).
Their mean token surprisal is lower than that of true negatives and missed onsets (1.42 vs.\ 2.00 and 1.98), so the score does not follow rare wording.
The 22 true positives look like the false positives on length and KL, so the score picks long sentences whether or not they open an event.
The 144 missed onsets are shorter (median 19 words) and carry 1.76 event mentions on average.
The highest-scoring non-onsets are descriptive passages:
\begin{quote}
{[prev]} The first place that I can well remember was a large pleasant meadow with a pond of clear water in it.\\
{[curr]} Some shady trees leaned over it, and rushes and water-lilies grew at the deep end.
\quotetag{(KL $=18.9$; no onset)}
\end{quote}
The lowest-scoring true onsets are short action clauses built from common words:
\begin{quote}
{[prev]} When they were grown up he was going to marry Eileen.\\
{[curr]} He hid under the table.
\quotetag{(KL $=1.04$; onset)}
\end{quote}
KL update measures how far the next-token distribution moves. A descriptive sentence can move it far when nothing happens, while a new realis event can arrive in a short, predictable clause.
The contrast points to assertion, aspect, agency, and causal state as variables for onset-sensitive signals beyond distributional change.

\section{Discussion}

The analyses answer three different questions, and each supports its own conclusion.

The first estimand is target predictability from local form, measured by the surface classifier. Broad transitions often coincide with new names, longer sentences, and changes in lexical content, and a 19-feature classifier recovers much of the broad target and very little of the onset proxy. Typing therefore reveals that broad boundary labels already carry local-form structure before any LM is involved.

The second estimand is the dependence of each scalar score on that form, measured by residualization and matching. About half of the selected KL score's broad alignment moves together with the 19 surface features, and the matched subset removes most of the rest. Aggregate agreement can therefore characterize a useful boundary score without showing that it responds to narrative state.

The third estimand is what trained readouts of model states recover (Table~\ref{tab:probes}). Given development labels, a state difference ranks onsets above fixed KL from the same model, so the weak scalar onset results do not show that the states lack this information. Conclusions about model-internal information belong to this estimand; the scalar results concern the scores themselves.

KL update and prompted judgments are the measures that earlier studies took as evidence of human-like event segmentation \citep{kumar2023bayesian,michelmann2025llmsegment}, which is why we test them. Their behavior on the onset proxy follows from what they compute: a scalar distributional shift responds to how much the next-token distribution moves, and that movement is large for long descriptive sentences and small for short action clauses. Detecting onsets may require knowing whether a predicate is asserted, changes an entity's state, or continues a causal chain, which richer readouts or structured state representations can target.

Future evaluations should report transition types separately and include a development-trained surface classifier, because single cues do not capture what local form predicts in combination. A score fitted to one target can be near chance on another: on the 130 audited gaps, the broad-trained surface classifier reaches 0.615 against the broad target and below 0.01 against either reader's boundaries. When the research question concerns a model's expectations, direct distributional measures are preferable to prompted judgments, whose scores vary with answer order.

\paragraph{Scope.}
The targets are span-derived proxies in English literary fiction at sentence granularity: event onset marks the return of an annotated realis event, and the shift targets mark changes in mentioned entities. The reader audit relates the onset proxy to reader-marked boundaries on seven passages. Model-level conclusions cover the evaluated suite and its scalar scores, and the later-excerpt analysis extends the surface result beyond the sampled openings within the same works.

\section{Conclusion}

We treat the question of what narrative transition scores measure as a measurement problem. \eventbound{} provides typed gap-level proxies derived from expert span annotations, a blind reader audit relates the onset proxy to reader-marked boundaries, and our evaluation compares label-free signal families across 33 models, and prompted judgments from Qwen2.5-0.5B-, Qwen2.5-7B-, Llama-3.1-8B-, and Mistral-7B-Instruct, with a trained surface-only classifier.
Broad-transition alignment of scalar LM scores is largely predictable from local form and travels with it under residualization and matching. Event onset is hard for every scalar score, including when the event is fully observed, while trained readouts of hidden states recover information that the scalar scores do not expose.
Transition typing, development-only selection, and surface conditioning together turn aggregate alignment into a specific test of what an LM score detects.

\section{Acknowledgments}
We thank the two readers who took part in the boundary audit.
This research was supported in part through research cyberinfrastructure resources and services provided by the Partnership for an Advanced Computing Environment (PACE) at the Georgia Institute of Technology, Atlanta, Georgia, USA.

\bibliography{references}

\clearpage
\setcounter{table}{0}
\setcounter{figure}{0}
\renewcommand{\thetable}{S\arabic{table}}
\renewcommand{\thefigure}{S\arabic{figure}}
\begin{center}{\LARGE\bf Supplementary Material}\end{center}

\section{Benchmark Semantics and Label Construction}
This supplement gives the label protocol, the reader audit, model coverage, prompt templates, scoring details, and the additional analyses cited in the main paper. All values are test-split \nauprc{} unless stated otherwise.

The evaluation distinguishes three related objects. LitBank supplies expert annotations of realis event and entity spans; \eventbound{} maps those spans deterministically to sentence-gap targets; event boundaries as readers report them and full narrative-state changes are broader psychological constructs. The reported LitBank agreement statistics characterize the source spans, our gap targets provide a reproducible operationalization at sentence resolution, and the reader audit relates the onset proxy to reader-marked boundaries.

Each passage is segmented into sentences whose character offsets refer to the BRAT source text of the LitBank work. An event or entity span is assigned to every sentence whose character range it overlaps. Event onset is positive when the current sentence contains at least one realis event mention and the previous sentence contains none. For the shift targets, a sentence's mention set holds the lowercased surface strings of its entity mentions of the relevant types, without alias resolution; the entity layer of the 60 source files contains a single pronoun among its 8{,}199 mentions, so pronominal reference does not enter these sets. A shift is positive when the Jaccard distance between consecutive sets is at least 0.75 and the current set is nonempty.

An earlier label build indexed BRAT spans with offsets from a different sentence segmentation. The released labels use the BRAT sentence offsets throughout; passage texts, the split, and all model scores are unchanged, and every label-dependent number in the paper and this supplement is computed from the released labels. A second implementation written independently of the label code verifies all 1{,}361 sentence texts against consecutive BRAT slices, all 4{,}752 event and 8{,}199 entity span texts against their source offsets, and reproduces all 6{,}505 gap-by-target values.

The surface classifier and LM signals have complementary roles. The classifier uses development labels to estimate local-form predictability, whereas the primary LM signals remain label-free. Their comparison asks whether observed alignment admits a strong local-form explanation; it does not rank two deployable systems.

\section{Reader Audit}
Seven test passages were drawn at random, giving 130 gaps. Two independent readers who are not authors of the paper completed the audit separately in a browser form that showed the full preceding context and the current sentence and no labels, scores, or model outputs. For each gap they answered whether a new event begins with the current sentence, whether the main participants change, whether the location changes, and what the preceding sentence mainly contains. All 130 gaps were answered by both readers with definite votes; no case was removed or adjudicated. Table~\ref{tab:auditfull} gives agreement and the boundary rates by gap type.

The audit also relates the other typed targets to the readers' judgments. Of the 10 and 9 boundaries, 8 and 6 fall on broad-positive gaps, which make up 94 of the 130 gaps. Of the 6 and 7 participant changes the readers marked, 5 and 7 fall on character-shift gaps (66 of 130), and of their 4 and 5 location changes, 3 and 4 fall on location-shift gaps (49 of 130). The shift targets therefore cover most reader-marked changes while also marking many mention changes that readers do not call a new event.

Scores fitted to one target need not transfer to another on the same gaps. On the 130 audited gaps, the broad-trained surface classifier reaches 0.615 \nauprc{} against the broad target but 0.009 and $-0.007$ against the two readers' boundaries, and the selected broad KL score reaches 0.188 against the broad target and 0.036 and 0.029 against the readers. These scores were frozen before the audit; no training, selection, or threshold uses reader votes.

\begin{table}[t]
\centering
{\small
\begin{tabular}{@{}lrr@{}}
\toprule
Agreement (130 gaps) & Agree & $\kappa$ \\
\midrule
New event begins & 125 & 0.716 \\
Participants change & 123 & 0.433 \\
Location changes & 127 & 0.655 \\
\midrule
Boundary rate by gap type & Reader A & Reader B \\
\midrule
Onset gaps (14) & 3/14 & 3/14 \\
Current sentence without event (95) & 2/95 & 3/95 \\
All gaps (130) & 10/130 & 9/130 \\
\midrule
Preceding event-free sentences (96) & Reader A & Reader B \\
\midrule
Ongoing state or description & 52 & 59 \\
General or habitual commentary & 31 & 19 \\
Nonactual or hypothetical & 3 & 8 \\
Heading or fragment & 6 & 7 \\
Specific action or change & 3 & 3 \\
Mixed or unsure & 1 & 0 \\
\bottomrule
\end{tabular}}
\caption{Reader audit on 130 test gaps from seven random passages. The readers marked 10 and 9 boundaries, 7 of them shared; 14 of the 19 boundary marks fall on the 35 gaps whose current sentence contains an annotated event.}
\label{tab:auditfull}
\end{table}

\section{Model Suite}
The 33 evaluated checkpoints span seven modern families plus two historical reference models:
Qwen3 dense 0.6B--32B, base and instruct (11 checkpoints; only instruct at 32B in our suite);
Qwen2.5 0.5B/1.5B, base and instruct (4);
Llama-3.2 1B/3B, base and instruct (4);
Llama-3.1 8B, base and instruct (2);
Gemma-3 1B/4B/12B, base and instruct (6);
Mistral-7B-v0.3, base and instruct (2);
OLMo-2-1124-7B, base and instruct (2);
and GPT-2 124M with Pythia-410M (2).
In the main paper, ``Inst.'' marks an instruction-tuned checkpoint and ``Base'' or an unmarked name a base checkpoint; Qwen3 instruct checkpoints carry no suffix on the Hugging Face Hub (for example \texttt{Qwen/Qwen3-1.7B}).
All models are evaluated with a local 512-token context; GPT-2 and Pythia also with the full passage prefix, which changes broad-target KL \nauprc{} by at most 0.007.
Qwen3 instruct checkpoints are scored on raw text without chat templates, which disables thinking-mode injection and keeps them comparable to base checkpoints.
Gemma-3 4B and 12B (loaded via \texttt{AutoModelForImageTextToText}) return NaN logits for text-only input, yielding no valid KL or surprisal candidates; Gemma-3-1B-Base yields partial coverage (172 candidates).
These checkpoints are excluded wherever the complete-coverage filter applies; their representation-change signals, which need hidden states rather than logits, are included for layers with complete coverage.
KL and surprisal coverage is complete for 28 checkpoints and representation change for all 33, giving 836 complete model, context, signal, and layer configurations.

\section{KL Update by Model and Scale}
\begin{figure}[t]
\centering
\includegraphics{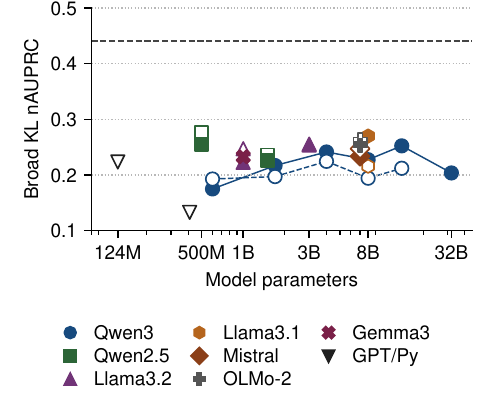}
\caption{Broad-target KL \nauprc{} against nominal parameter count for the 28 checkpoints (open markers base, filled markers instruct; lines connect the Qwen3 base and instruct series). The dashed horizontal line marks the surface classifier (0.441).}
\label{fig:scaling}
\end{figure}

Table~\ref{tab:klmatrix} lists test \nauprc{} of the top-100 KL update for every checkpoint with complete coverage. Parameter counts are nominal checkpoint sizes (for example 7B for Mistral-7B and OLMo-2-7B, 8B for Llama-3.1-8B). Across the 28 checkpoints, Spearman's $\rho$ between nominal size and broad \nauprc{} is 0.09 ($p=0.65$); within the five Qwen3 base checkpoints it is 0.50 ($p=0.39$). Over the 12 matched base/instruct pairs, the instruct checkpoint is lower in 6 and the mean instruct-minus-base difference is 0.006. Figure~\ref{fig:scaling} plots the broad column against size.

\begin{table*}[t]
\centering
{\small
\begin{tabular}{@{}lrrrrrr@{}}
\toprule
Checkpoint & Size (B) & Broad & Onset & Character & Location & Entity \\
\midrule
GPT-2 & 0.124 & 0.223 & 0.032 & 0.137 & 0.104 & 0.196 \\
Pythia-410M & 0.41 & 0.133 & 0.004 & 0.079 & 0.077 & 0.153 \\
Qwen2.5-0.5B & 0.5 & 0.276 & 0.037 & 0.095 & 0.156 & 0.254 \\
Qwen2.5-0.5B-Inst. & 0.5 & 0.255 & 0.039 & 0.072 & 0.146 & 0.238 \\
Qwen3-0.6B-Base & 0.6 & 0.193 & 0.047 & 0.117 & 0.079 & 0.171 \\
Qwen3-0.6B-Inst. & 0.6 & 0.175 & 0.038 & 0.097 & 0.070 & 0.164 \\
Gemma-3-1B-Inst. & 1.0 & 0.233 & 0.025 & 0.120 & 0.068 & 0.173 \\
Llama-3.2-1B & 1.0 & 0.247 & 0.038 & 0.124 & 0.130 & 0.224 \\
Llama-3.2-1B-Inst. & 1.0 & 0.223 & 0.023 & 0.108 & 0.121 & 0.207 \\
Qwen2.5-1.5B & 1.5 & 0.235 & 0.040 & 0.121 & 0.107 & 0.221 \\
Qwen2.5-1.5B-Inst. & 1.5 & 0.227 & 0.038 & 0.109 & 0.111 & 0.214 \\
Qwen3-1.7B-Base & 1.7 & 0.197 & 0.054 & 0.123 & 0.097 & 0.191 \\
Qwen3-1.7B-Inst. & 1.7 & 0.217 & 0.048 & 0.132 & 0.090 & 0.207 \\
Llama-3.2-3B & 3.0 & 0.254 & 0.021 & 0.114 & 0.149 & 0.260 \\
Llama-3.2-3B-Inst. & 3.0 & 0.255 & 0.034 & 0.125 & 0.130 & 0.238 \\
Qwen3-4B-Base & 4.0 & 0.224 & 0.037 & 0.130 & 0.100 & 0.222 \\
Qwen3-4B-Inst. & 4.0 & 0.241 & 0.054 & 0.121 & 0.096 & 0.216 \\
Mistral-7B & 7.0 & 0.247 & 0.009 & 0.151 & 0.111 & 0.230 \\
Mistral-7B-Inst. & 7.0 & 0.234 & 0.008 & 0.149 & 0.110 & 0.226 \\
OLMo-2-7B & 7.0 & 0.263 & 0.046 & 0.151 & 0.115 & 0.238 \\
OLMo-2-7B-Inst. & 7.0 & 0.253 & 0.045 & 0.138 & 0.092 & 0.199 \\
Llama-3.1-8B & 8.0 & 0.216 & 0.029 & 0.098 & 0.102 & 0.198 \\
Llama-3.1-8B-Inst. & 8.0 & 0.270 & 0.040 & 0.119 & 0.113 & 0.226 \\
Qwen3-8B-Base & 8.0 & 0.194 & 0.031 & 0.087 & 0.104 & 0.187 \\
Qwen3-8B-Inst. & 8.0 & 0.227 & 0.050 & 0.115 & 0.085 & 0.190 \\
Qwen3-14B-Base & 14.0 & 0.212 & 0.047 & 0.122 & 0.097 & 0.206 \\
Qwen3-14B-Inst. & 14.0 & 0.252 & 0.051 & 0.154 & 0.109 & 0.232 \\
Qwen3-32B-Inst. & 32.0 & 0.204 & 0.031 & 0.110 & 0.102 & 0.197 \\
\midrule
Surface classifier & & 0.441 & 0.096 & 0.317 & 0.283 & 0.454 \\
\bottomrule
\end{tabular}}
\caption{Test \nauprc{} of the top-100 KL update (16-token prefix, 512-token context) for the 28 checkpoints with complete logit coverage. Test-set maxima are descriptive; selection-aware results are in the main paper.}
\label{tab:klmatrix}
\end{table*}

\section{Per-Model and Residualization Diagnostics}
\begin{figure*}[t]
\centering
\includegraphics{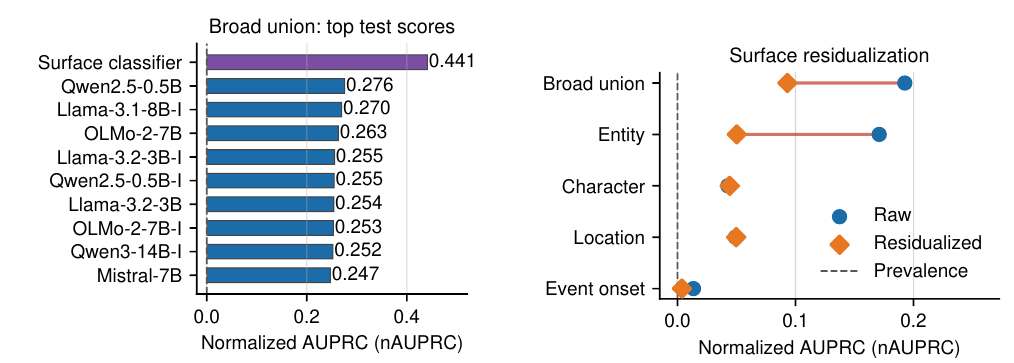}
\caption{Additional diagnostics. Left: the ten highest broad-union test scores, all KL update apart from the surface classifier (test maxima, descriptive). Right: raw versus surface-residualized \nauprc{} for the development-selected signal of each transition type.}
\label{fig:appendix-diagnostics}
\end{figure*}

Figure~\ref{fig:appendix-diagnostics} shows the highest broad-union test scores and raw versus surface-residualized \nauprc{} for the development-selected signal of each transition type; Table~\ref{tab:residual} lists the values. The residualization regresses the LM score on the 19 standardized surface features over the test gaps without labels and evaluates the residual; the drop interval refits the regression in every bootstrap resample.

\begin{table}[t]
\centering
{\small
\begin{tabular}{@{}lrrr@{}}
\toprule
Target & Raw & Residual & Drop 95\% CI \\
\midrule
Broad union & 0.193 & 0.093 & [0.057, 0.143] \\
Entity shift & 0.171 & 0.050 & [0.073, 0.165] \\
Character shift & 0.043 & 0.044 & [$-$0.053, 0.052] \\
Location shift & 0.049 & 0.050 & [$-$0.052, 0.053] \\
Event onset & 0.014 & 0.004 & [$-$0.006, 0.025] \\
\bottomrule
\end{tabular}}
\caption{Surface residualization of the development-selected label-free signal for each target (signals as in the main paper's type table).}
\label{tab:residual}
\end{table}

\section{Development-Selection Stability}
Five development-only selection rules (full development set, mean and minimum over leave-one-passage-out folds, and mean and 10th percentile over passage bootstraps) produce broad-target test \nauprc{} between 0.193 and 0.247, always below the surface classifier's 0.441. In leave-one-development-passage-out selection, Qwen3-0.6B-Base KL wins 9 of 12 folds, and both fold winners are KL signals. On the onset proxy the development candidates lie close together, and the five rules give test \nauprc{} between 0.008 and 0.014, below the surface classifier's 0.096. Table~\ref{tab:selection-stability} summarizes these results; no test labels enter any selection rule.

A second analysis resamples development and test passages jointly (1{,}000 replicates): each replicate refits the surface classifier on the resampled development passages, reselects among all 836 LM configurations, and evaluates both on the resampled test passages. Table~\ref{tab:joint} reports the surface-minus-selected-LM gap.

\begin{table}[t]
\centering
{\small
\begin{tabular}{@{}lrrr@{}}
\toprule
Target & Full freq. & LOO wins & Rule test range \\
\midrule
Broad union & 0.194 & 9/12 & 0.193--0.247 \\
Event onset & 0.008 & 3/12 & 0.008--0.014 \\
\bottomrule
\end{tabular}}
\caption{Passage-level selection stability. Full freq.\ is the bootstrap frequency of the configuration selected on all development passages; LOO wins counts leave-one-out folds selecting that configuration. The final column evaluates the choices of five development-only rules once on test.}
\label{tab:selection-stability}
\end{table}

\begin{table}[t]
\centering
{\small\setlength{\tabcolsep}{5pt}
\begin{tabular}{@{}lrrr@{}}
\toprule
Target & Median gap & 95\% interval & Selected configs \\
\midrule
Broad union & 0.196 & [0.008, 0.395] & 40 \\
Event onset & 0.063 & [$-$0.011, 0.148] & 80 \\
\bottomrule
\end{tabular}}
\caption{Joint development/test passage bootstrap of the surface-minus-selected-LM gap, with the classifier refit and the LM configuration reselected in every replicate.}
\label{tab:joint}
\end{table}

\section{Observation Window and Vocabulary Cutoff}
Table~\ref{tab:window} varies the scored prefix (16 tokens, 32 tokens, whole sentence) and the vocabulary cutoff (top-50, top-100, top-500, full vocabulary) for Mistral-7B, Llama-3.1-8B, and Qwen3-0.6B-Base; sentences no longer than the prefix are read in full. With each model's tokenizer, the event mention of an onset positive lies fully inside the first 16 tokens for 128 of 166 positives with Mistral and 131 with Llama and Qwen, and inside the first 32 tokens for 151 and 154. Restricting the onset evaluation to fully observed positives and all 881 negatives gives 0.006 (Mistral), 0.016 (Llama), and 0.035 (Qwen). The top-100 union keeps on average 91\% and 96\% of next-token mass before and after the prefix for Mistral, 87\% and 97\% for Llama, and 92\% and 89\% for Qwen.

\begin{table}[t]
\centering
{\small\setlength{\tabcolsep}{3.5pt}
\begin{tabular}{@{}llrrrr@{}}
\toprule
& & \multicolumn{2}{c}{Broad} & \multicolumn{2}{c}{Onset} \\
\cmidrule(lr){3-4}\cmidrule(lr){5-6}
Model & Window & top-100 & full & top-100 & full \\
\midrule
Mistral-7B & 16 & 0.247 & 0.245 & 0.009 & 0.010 \\
 & 32 & 0.293 & 0.290 & $-$0.005 & $-$0.004 \\
 & sentence & 0.029 & 0.033 & $-$0.016 & $-$0.014 \\
Llama-3.1-8B & 16 & 0.214 & 0.213 & 0.029 & 0.029 \\
 & 32 & 0.297 & 0.299 & 0.010 & 0.011 \\
 & sentence & 0.054 & 0.059 & 0.003 & 0.003 \\
Qwen3-0.6B-Base & 16 & 0.193 & 0.187 & 0.047 & 0.047 \\
 & 32 & 0.381 & 0.384 & 0.005 & 0.008 \\
 & sentence & 0.108 & 0.105 & 0.007 & 0.009 \\
\bottomrule
\end{tabular}}
\caption{KL update under alternative observation windows and vocabulary cutoffs (test \nauprc). Top-50 and top-500 lie within 0.004 of top-100 in every row. The surface classifier reaches 0.441 (broad) and 0.096 (onset).}
\label{tab:window}
\end{table}

\section{Entity Identity and Later Excerpts}
Two variants rebuild the shift labels from LitBank's gold coreference layer and repeat development selection. With gold identities for the same entity-layer mentions, development selection chooses Pythia-410M KL with the full passage prefix, and the surface classifier leads with 0.422 against 0.106 (paired difference 0.316, CI $[0.212, 0.414]$). With the full coreference mention layer including pronouns, selection chooses Mistral-7B KL, and the surface classifier leads with 0.369 against 0.108 (difference 0.261, CI $[0.165, 0.355]$).

For the later excerpts, each of the 60 works contributes the next non-overlapping 500--700-word window from the same LitBank sample. The surface classifier and its feature scaling are frozen from the 254 opening development gaps, and the LM score is the opening-development-selected Qwen3-0.6B-Base KL with the fixed 16-token, top-100 configuration; no later-excerpt data are used for fitting or selection. Table~\ref{tab:later} reports the 1{,}242 later test gaps. On the onset proxy the surface classifier leads at every window and cutoff, with the paired interval above zero in all twelve settings (KL between 0.011 and 0.046). For the broad target, the same Qwen checkpoint reaches 0.437 with a 32-token prefix and 0.142 with the whole sentence.

\begin{table}[t]
\centering
{\small
\begin{tabular}{@{}lrrr@{}}
\toprule
Target (positives) & Surface & Qwen KL & Paired 95\% CI \\
\midrule
Broad union (807) & 0.371 & 0.294 & [$-$0.039, 0.188] \\
Event onset (210) & 0.213 & 0.044 & [0.089, 0.238] \\
\midrule
Character shift (609) & 0.304 & & \\
Location shift (299) & 0.271 & & \\
Entity shift (738) & 0.388 & & \\
\bottomrule
\end{tabular}}
\caption{Later excerpts of the 48 test works (1{,}242 gaps), with the surface classifier and the LM configuration frozen from the opening passages.}
\label{tab:later}
\end{table}

\section{Prompt Templates and Prompted Models}
The eight templates cross four question formats with two answer orders: a basic \yes/\nno{} question (``Did the current sentence begin a new event relative to the previous context?''), the same question preceded by an event definition (``An event is a coherent stretch of narrative in which the same main activity, goal, situation, location, time, or perspective is maintained.''), a boundary-before phrasing (whether a boundary occurred before the current sentence), and an A/B labeled variant.
The model input is the preceding context (up to 2{,}500 characters) followed by the current sentence; the score is the log-probability margin between the transition answer and the continuation answer.
Table~\ref{tab:families} of the main paper pools the eight templates into one ranking of 8{,}376 gap-template rows; the template means below instead average eight separate 1{,}047-gap evaluations.
Table~\ref{tab:templates} reports per-template broad-union \auprc{} for Qwen2.5-0.5B-Instruct, where the \nno-first order is higher for all three \yes/\nno{} phrasings, by 0.032 on average. Table~\ref{tab:prompt-models} gives the four prompted models.

\begin{table}[t]
\centering
{\small
\begin{tabular}{@{}lrrr@{}}
\toprule
Phrasing & \yes-first & \nno-first & Gap \\
\midrule
Basic & 0.737 & 0.778 & $-$0.041 \\
With event definition & 0.737 & 0.773 & $-$0.036 \\
Boundary-before & 0.737 & 0.754 & $-$0.018 \\
A/B labels & 0.723 & 0.744 & $-$0.021 \\
\bottomrule
\end{tabular}}
\caption{Per-template broad-union \auprc{} for Qwen2.5-0.5B-Instruct. Gap is \auprc{} with the transition answer first minus \auprc{} with the continuation answer first. Test prevalence is 0.741.}
\label{tab:templates}
\end{table}

\begin{table}[t]
\centering
{\small
\begin{tabular}{@{}lrrrr@{}}
\toprule
& \multicolumn{2}{c}{Broad} & \multicolumn{2}{c}{Onset} \\
\cmidrule(lr){2-3}\cmidrule(lr){4-5}
Instruct model & Mean & Best & Mean & Best \\
\midrule
Qwen2.5-0.5B & 0.026 & 0.142 & 0.023 & 0.035 \\
Llama-3.1-8B & $-$0.010 & 0.053 & 0.012 & 0.029 \\
Mistral-7B & 0.060 & 0.214 & 0.024 & 0.048 \\
Qwen2.5-7B & 0.109 & 0.201 & 0.065 & 0.141 \\
\midrule
Surface classifier & 0.441 & & 0.096 & \\
\bottomrule
\end{tabular}}
\caption{Prompted \yes/\nno{} margins with the eight templates (test \nauprc). Mean averages the eight per-template values; Best is the descriptively best template on test.}
\label{tab:prompt-models}
\end{table}

\section{Localization and Precision--Recall Points}
\locf@$k$ selects as many top-scoring gaps as there are true transitions and matches predictions to true transitions in the same passage one-to-one: taken in text order, each prediction claims the nearest unclaimed true transition within $k$ gaps. For the broad union, the surface classifier reaches \locf@0/@1 of 0.807/0.874 and the selected Qwen3-0.6B-Base KL 0.799/0.869. For the onset proxy, the surface classifier reaches 0.265/0.452, the selected Llama-3.1-8B-Instruct layer-9 signal 0.157/0.205, and the development-selected Mistral-7B KL 0.133/0.331. Table~\ref{tab:pr} gives precision at three recall levels.

\begin{table}[t]
\centering
{\small
\begin{tabular}{@{}lrrrr@{}}
\toprule
& \multicolumn{2}{c}{Broad ($\pi=0.741$)} & \multicolumn{2}{c}{Onset ($\pi=0.159$)} \\
\cmidrule(lr){2-3}\cmidrule(lr){4-5}
Recall & Surface & Sel.\ LM & Surface & Sel.\ LM \\
\midrule
0.25 & 0.898 & 0.813 & 0.277 & 0.170 \\
0.50 & 0.868 & 0.813 & 0.215 & 0.170 \\
0.75 & 0.816 & 0.808 & 0.194 & 0.162 \\
\bottomrule
\end{tabular}}
\caption{Precision at three recall levels (highest precision among cutoffs reaching that recall) for the surface classifier and the development-selected label-free signal (Qwen3-0.6B-Base KL for broad, Llama-3.1-8B-Instruct layer-9 change for onset).}
\label{tab:pr}
\end{table}

\section{Scoring and Reproducibility Details}
Scoring uses Hugging Face \texttt{transformers} 4.52.4, PyTorch 2.7.0 (CUDA 12.6), float16, single-GPU inference on NVIDIA H100/H200 SXM5 80\,GB nodes running Linux (RHEL 9) on a SLURM cluster. Layer-7 states for the full-state probes are extracted with the same code in float32 on CPU, keeping the first nine decoder blocks, since the layer-7 output does not depend on later blocks. Probes use scikit-learn 1.6.1 (balanced logistic regression with five-fold passage-grouped cross-validation over $C\in\{10^{-4},\ldots,1\}$ for full-state probes and $\{10^{-3},\ldots,10\}$ for scalar-feature probes, with scaling and PCA, computed by exact SVD, fit inside each development fold).
Total compute was $\approx$150 GPU-hours.
Each model score is a single deterministic forward pass over frozen weights without sampling; the stochastic components, bootstrap resampling and probe cross-validation, use fixed seeds.
\auprc{} is average precision with tied scores grouped (scikit-learn \texttt{average\_precision\_score}). Paired bootstraps draw the 48 test passages with replacement 1{,}000 times; $p$ is the fraction of replicates in which the difference is not positive, with a plus-one correction.
Score files carry content hashes of each scored unit and its context, and the released per-gap scores allow recomputing all reported metrics on CPU.
For the surprisal family, the Spearman correlation between unit surprisal and prefix-16 surprisal across test gaps averages $\rho=0.853$ (range 0.808--0.921) over 25 models.
Representation-change model and layer selection uses the development split only.

\section{Label-Threshold Sensitivity}
We rebuild character, location, and entity shifts at Jaccard-distance thresholds 0.50, 0.75, and 1.00, refit the surface classifier on development data, and reevaluate two fixed KL checkpoints.
Table~\ref{tab:thresholds} shows that the surface-over-KL ordering holds at every threshold.

\begin{table}[t]
\centering
{\small
\begin{tabular}{@{}rrrrr@{}}
\toprule
$\tau$ & Broad $\pi$ & Surface & Dev-selected KL & Test-best KL \\
\midrule
0.50 & 0.768 & 0.489 & 0.211 & 0.286 \\
0.75 & 0.741 & 0.441 & 0.193 & 0.276 \\
1.00 & 0.715 & 0.328 & 0.161 & 0.248 \\
\bottomrule
\end{tabular}}
\caption{Broad-target \nauprc{} under alternative shift thresholds $\tau$.
The two KL checkpoints are fixed across rows: Qwen3-0.6B-Base (selected on development data at $\tau=0.75$) and the descriptively test-best Qwen2.5-0.5B.}
\label{tab:thresholds}
\end{table}

\section{Surface Feature Importance}
For the broad union, the largest standardized coefficients belong to the capitalized-word count of the current sentence (1.22), its word count (0.98), the absolute change in word count (0.73), and an initial discourse cue (0.54), while the capitalized-word count of the previous sentence enters negatively ($-0.42$). New names and longer current sentences thus mark broad transitions. For the onset proxy, the current sentence's word count (0.97) is positive and the previous sentence's word count ($-0.82$) and punctuation strength ($-0.58$) are negative, so onsets tend to follow short, lightly punctuated sentences.

\end{document}